\documentclass[letterpaper]{article} % DO NOT CHANGE THIS
\usepackage{aaai2027}  % DO NOT CHANGE THIS
\usepackage[hyphens]{url}  % DO NOT CHANGE THIS
\usepackage{graphicx} % DO NOT CHANGE THIS
\usepackage{natbib}  % DO NOT CHANGE THIS AND DO NOT ADD ANY OPTIONS TO IT
\usepackage{caption} % DO NOT CHANGE THIS AND DO NOT ADD ANY OPTIONS TO IT
\usepackage{algorithm}
\usepackage{algorithmic}

\usepackage{amsmath}
\usepackage{amssymb}
\usepackage{amsthm}
\usepackage{mathtools}
\usepackage{bm}
\usepackage{booktabs}

\theoremstyle{plain}
\newtheorem{theorem}{Theorem}
\newtheorem{proposition}{Proposition}

\theoremstyle{definition}
\newtheorem{definition}{Definition}
\newtheorem{assumption}{Assumption}

\theoremstyle{remark}
\newtheorem{remark}{Remark}

\newcommand{\trans}{f}
\newcommand{\Cset}{\mathcal{C}}
\newcommand{\Yset}{\mathcal{Y}}
\newcommand{\Aset}{\mathcal{A}}
\newcommand{\Vset}{V}
\newcommand{\Prob}{\mathbb{P}}
\newcommand{\E}{\mathbb{E}}
\newcommand{\KL}[2]{D_{\mathrm{KL}}\!\left(#1\,\middle\|\,#2\right)}

\newcommand{\Obs}{O}
\newcommand{\simplex}{\Delta}

\usepackage{newfloat}
\usepackage{listings}
\DeclareCaptionStyle{ruled}{labelfont=normalfont,labelsep=colon,strut=off} % DO NOT CHANGE THIS
\floatstyle{ruled}
\newfloat{listing}{tb}{lst}{}
\floatname{listing}{Listing}

\usepackage{booktabs}

\title{Certified Capability Identification in Controlled Probabilistic Automata}

\author{
    Armita Kazeminajafabadi\textsuperscript{\rm 1},
    Tian Lan\textsuperscript{\rm 2},
    Mohsen Imani\textsuperscript{\rm 3},
    Nathaniel D. Bastian\textsuperscript{\rm 4},
    Mahdi Imani\textsuperscript{\rm 1}
}

\affiliations{
    \textsuperscript{\rm 1}Northeastern University\\
    \textsuperscript{\rm 2}George Washington University\\
    \textsuperscript{\rm 3}University of California, Irvine\\
    \textsuperscript{\rm 4}Syracuse University\\
    kazeminajafabadi.a@northeastern.edu,
    tlan@email.gwu.edu,
    m.imani@uci.edu,
    ndbastia@syr.edu,
    m.imani@northeastern.edu
}

\begin{document}

\maketitle

\begin{abstract}
A probing agent interacting with a system to decide which of its hidden properties is active often faces constraints that standard active testing ignores. 
For instance, a probe could become available only after earlier actions establish it, and it may irreversibly destroy evidence that a later decision would need. 
Despite usual setup with freely repeatable queries, this analysis focuses on identification through action relations within a single realized run. While the information a policy gather may increase indefinitely in expectation, in a single run the necessary evidence may remain unattainable. This highlights a fundamental challenge in the problem's complexity.
We capture an agent’s knowledge with a controlled probabilistic automaton and make three contributions. First, a stopping rule that declares the target property with a prescribed error rate under any policy. Second, a completion analysis showing that a positive per-run evidence rate suffices to decide, while mutually exclusive irreversible branches make such a rate unattainable for all policies. Third, we formulate worst-case probe planning as a linear program over automaton node-edge visit counts and approximate it with a receding-horizon planner. On a synthetic cyber-defense task, the planner identifies the active capability from fewer probes than strong baselines and adapts as the target property changes.
\end{abstract}

\begin{links}
    \link{Code}{https://github.com/ArmitaKazemiNajafabadi/identification-automata.git}
    % \link{Datasets}{https://aaai.org/example/datasets}
    % \link{Extended version}{https://aaai.org/example/extended-version}
\end{links}

\section{Introduction}
\label{sec:introduction}
We study an agent that probes a system to decide which of several hidden properties is active, when the interaction itself controls what future evidence remains available. Each probe reveals information while also constraining later choices, and the decision must be reached within one run.
Although the system configuration is unknown, its responses carry information about it; a cache with a hidden state, for example, reveals itself through the response-time patterns that repeated requests expose. The agent seeks an ordering of probes that resolves the target property in as few probes as possible. 

However, probing in many real systems deviates from conventional experimental design in two ways. First, an action is available only after the agent has reached the state that enables it, so the set of feasible actions at any moment could potentially change. Second, some actions are irreversible, moving the system into a region from which certain responses can no longer be observed, which removes evidence the agent could otherwise have collected. 
Such single-run identification arises in hardware and software testing, fault diagnosis, and scientific experimentation. 
The central difficulty is that a policy can be optimal in expectation while failing on an individual run. When the evidence for two competing labels lies behind branches that cannot both be entered, an average over runs credits a policy with information that no single run receives. We formalize this failure and give conditions under which it can and cannot be avoided. 

Our contributions are as follows. We formulate the problem as a controlled probabilistic automaton in which all configurations share one transition skeleton, and configurations with the same operational consequence form one class, so the agent decides a class label rather than a full configuration. We establish a stopping rule that declares the label at a prescribed error probability under any policy and any stopping time. We then show a positive evidence rate is sufficient for declaration, while mutually exclusive irreversible branches prevent any policy from attaining such a rate even if expected information grows without bound. Finally, we show that visit counts are a sufficient planning statistic and that a single occupancy measure scores every candidate configuration, casting worst-case planning as a linear program (LP) that we approximate with a receding-horizon planner. We evaluate the planner on a synthetic cyber-defense task against strong baselines.

\section{Related Work}
\label{sec:related}
\textbf{Fixed-confidence identification and anytime-valid inference.}
Fixed-confidence methods repeatedly select probes and stop once the evidence declares an answer with high confidence \cite{jourdan2023, poiani2025non, jin2024optimal, garivier2016trackandstop, degenne2019pureexploration}.
These methods assume every probe is always available and freely repeatable.
Built upon e-process for continuous monitoring \cite{ramdas2023gametheoretic,waudby2024anytime,ruf2023composite,howard2021timeuniform}, our method controls error while accounting for prerequisites and irreversibility of probes.

\textbf{Model discrimination and fault diagnosis.}
Active discrimination designs input signals (probes) that make system responses informative enough for identification \cite{guo2023active, Ruochen2026active, Massa2024active, punchochar2022afd}. Diagnosability methods ask whether a fault can eventually be inferred and kept detectable \cite{Hu2024diag, miao2025active,bertrand2014active}. Some designs also consider that an experiment (probe) becomes available in a sequence \cite{mutny2023markov,desanti2024geometric,tan2024ipp, folch2024tcbo}. 
% \cite{folch2024tcbo} cast transition-constrained design as a Markov decision process and optimize an expected acquisition over policies. 
Eventual detectability and parameter accuracy are the main focus of this line; we instead provide a labeled decision with a stated error guaranty on the single realized run and treat irreversibility as the permanent loss of evidence.

\textbf{Policy-based and amortized experiment design.}
A large body of work learns a policy that selects the most informative experiment at each step, from Chernoff-style sampling \cite{naghshvar2013active,mukherjee2022chernoff} to RL-trained \cite{blau2022sed} and amortized designs that can target a chosen property while treating the rest as nuisance \cite{ivanova2023cobed,huang2024decisionbed,iollo2025contrastive,huang2025aline}, with Inside-Out SMC$^2$ \cite{iqbal2024nesting} handling order-dependent data closest to ours. However, as they all optimize information averaged over trajectories, a realized run may lack enough evidence to decide. 

\textbf{Belief-space planning.}
Planning in belief space with an information reward, is formalized by the $\rho$-POMDP \cite{araya2010rhopomdp, Bovy2025POMDP}, scaled by online solvers with reacher state and action space 
% \cite{silver2010pomcp, ye2017despot, Barenboim2023pomdp, Yotam2024pomdp},
\cite{ye2013despot, Barenboim2023pomdp, Yotam2024pomdp},
and extends to targeting a function of the system through goal-oriented \cite{zhong2024gooed,chakraborty2024likelihoodfree} and Bayes-adaptive \cite{duff2002bamdp,doshivelez2016hipmdp} planning. These planners spread probability mass across branches of the belief tree, whereas an irreversible run commits to one branch and can yield no evidence even when the expected information is high.

\textbf{Positioning.}
Prior work either assumes freely repeatable experiments, optimizes average information without guaranteeing sufficiency for any single run, or considers only whether identification is eventually possible. The present method is the first to certify capability identification on the single realized trajectory of the agent, accounting for both action prerequisites and irreversibility.

\section{Controlled Probabilistic Automata}
\label{sec:automaton}
Let $\Theta=\{\theta_1,\dots,\theta_K\}$ be a finite set of $K$ potential system configurations. Each configuration is a particular combination of enabled features and parameters. For a computer security system, this may include whether a firewall or antivirus is enabled and the number of deployed honeypots.
A capability space $\mathcal C$ defines what operationally matters. Instead of full identification of a configuration $\theta$, the agent identifies the class of configurations sharing a label $c=\phi(\theta)\in\mathcal C$, where $\phi:\Theta\to\mathcal C$ collapses configurations that share the same operational consequence, for instance whether the system can detect or block a phishing attack.

\begin{definition}
\label{def:automaton}
A controlled probabilistic automaton is a tuple
\[
\mathcal{M}
=
\bigl(
\Theta,\mathcal{V},v_0,\Aset,\Yset,\trans,
\{\Obs_\theta\}_{\theta\in\Theta},\phi,\kappa
\bigr)
\]
where $\mathcal{V}$ is the agent's finite set of information states (nodes), $v_0\in\mathcal{V}$ is the initial node, $\Aset(v)\subseteq\Aset$ is the set of feasible actions at node $v \in \mathcal{V}$, $\Yset$ is a finite observation alphabet, $\trans:\mathcal{V}\times\Aset\times\Yset\to\mathcal{V}$ is a deterministic node transition, $\Obs_\theta(\cdot\mid v,a)\in\simplex(\Yset)$ is the observation kernel under configuration $\theta$, $\phi:\Theta\to\Cset$ maps a configuration to a capability, and $\kappa(v,a)\ge 0$ is the deterministic cost of taking action $a \in \Aset(v)$ at node $v$. 
\end{definition}

All configurations share the same parameters $G:= (\mathcal{V},\Aset,\Yset,\trans)$, called the shared skeleton, and differ only through their observation kernels $\{\Obs_\theta\}_{\theta \in \Theta}$. This is a modeling choice rather than an assumption as configuration-dependent action or transition can be augmented to the state. The skeleton edges $f$ encode the prerequisite structure of the interaction. Terminal states are reachable only after intermediate states are seen (e.g., footholds preceding data exfiltration).
The realized configuration $\theta^\star\in\Theta$ is unknown, so the generating kernel $\Obs_{\theta^\star}$ is unknown and the agent must resolve its label $c^\star=\phi(\theta^\star)$ from the observations alone. 
Through interaction, the agent accumulates the observations that inform its reasoning about $c^\star$. At time $t$, the agent occupies state $v_t$, selects a feasible action $a_t\in\Aset(v_t)$, receives $y_{t+1}\sim\Obs_{\theta^\star}(\cdot\mid v_t,a_t)$, and transitions to $v_{t+1}=\trans(v_t,a_t,y_{t+1})$. One such sequence is a run or trajectory. Define the alternative set:
\begin{align}\label{alt}
\operatorname{Alt}_{\phi}(\theta)
=
\{{\theta'}\in\Theta:\phi({\theta'})\neq\phi(\theta)\}, \quad  \forall \phi, \forall \theta.
\end{align}
The agent succeeds if, at any time, it declares a $\theta \notin \operatorname{Alt}_{\phi}(\theta^*)$. Success is possible only when the observation kernels of $\theta^\star$ and every configuration in $\operatorname{Alt}_{\phi}(\theta^\star)$ can be distinguished along some feasible run (Proposition~\ref{prop:structural-quotient}).

\section{Evidence and Distinguishability}
\label{sec:filtering}
Consider an experienced trajectory of nodes, actions, and observations $h_T:=(v_{0:T},a_{0:T-1},y_{1:T})\sim H_T$ , called the history of the probing agent up to time $T$. We ask two questions: how likely each configuration is given the trajectory, $P(\phi(\theta)\mid h_T)$, and how far apart two configurations are in trajectory law, $\KL{P(H_T\mid\theta)}{P(H_T\mid\theta')}$. 
For the posterior and evidence expressions below we take $\phi$ to be the identity. Note that the capability label is simply recovered by $P(\phi(\theta)\mid h_t) = \sum_{\theta':\,\phi(\theta')=\phi(\theta)}P(\theta'\mid h_t)$.

We assume the current node is a sufficient statistic for predicting future observations, so the agent need not keep the full history. 

\begin{assumption}[Controlled predictive-state sufficiency]\label{assumption} For every configuration $\theta\in\Theta$, every feasible action $a$, and every observation $y$,
\[
P\!\left(y\mid v_{0:t},a_{0:t-1},y_{1:t},\,a_t=a, \theta\right )
=\Obs_\theta(y\mid v_t,a).
\]
\end{assumption}
Under this assumption the node replaces the full history inside the likelihood and each configuration induces a controlled node transition kernel:
\begin{align}
\label{eq:induced-transition}
&P_\theta(v'\mid v,a)
=\!\!\sum_{y:\,\trans(v,a,y)=v'}\!\!\Obs_\theta(y\mid v,a),
\notag\\
&P_\theta(y,v'\mid v,a)
=\Obs_\theta(y\mid v,a)\,\mathbf 1\{v'=\trans(v,a,y)\},
\end{align}
where the latter is the joint probability of the next observation and node. The purpose of this node abstraction is to merge histories only when doing so preserves the predictive distribution of future observations. Otherwise, $\mathcal{V}$ could be appended with representative states.
Let $N_{h_T}$ capture repeated evidence in the history $h_T$ as: 
\begin{align}
N_{h_T}(v,a,y)=\sum_{t=0}^{T-1}\mathbf 1\{v_{t}=v,\,a_{t}=a,\,y_{t+1}=y\},
\end{align} these counts are the evidence that separates the true configuration from the others.

The following proposition demonstrates a compact representation for likelihood $L_t(\theta):=P(h_t\mid \theta)$, posterior $b_t:= P(\theta \mid h_t)$, and identifies the evidence that separates two configurations.
\begin{proposition}[Count-sufficient posterior and pairwise evidence]
\label{prop:count-evidence}
Fix a policy $\pi$ for the probing agent under Assumption~\ref{assumption}. 
\emph{(I) The likelihood and posterior are as:}
\[
L_T(\theta)\!=\!\prod_{t=0}^{T-1}\Obs_\theta(y_{t+1}\mid v_t,a_t),  b_T(\theta)\!=\! \frac{\;b_0(\theta)L_T(\theta)}{\;\underset{\theta' \in \Theta}{\sum}b_0(\theta')L_T(\theta')},
\] where $b_0$ is a prior over configurations.

\emph{(II) Expected evidence is accumulated local KL.}
The realized log-likelihood ratio is a count-weighted sum of per-probe log-ratios,
\[
\log\frac{L_T(\theta)}{L_T(\theta')}
=\sum_{(v,a,y) \in h_T}N_{h_T}(v,a,y)\,
\log\frac{\Obs_\theta(y\mid v,a)}{\Obs_{\theta'}(y\mid v,a)},
\]
and its expectation under the true configuration equals the path KL divergence,
\[
\KL{P_\theta^\pi(H_T)}{P_{\theta'}^\pi(H_T)}
=\E_\theta^\pi\!\left[\log\frac{L_T(\theta)}{L_T(\theta')}\right].
% =\E_\theta^\pi\!\left[\sum_{t=0}^{T-1}d_{\theta,\theta'}(v_t,a_t)\right],
\]
Here $L_T(\theta)$ is treated as a random variable and $P_\theta^\pi$  is trajectory likelihood under configuration $\theta$ following policy $\pi$.
\end{proposition}
The proof follows from Bayes' rule, the chain rule, and Assumption~\ref{assumption} (see Supplementary Proofs).

\subsection{Structural Distinguishability}
\label{sec:distinguishability}
Before optimizing probes, we ask whether two configurations can be told apart and how much evidence separates them. We assume for every reachable $(v,a)$ and every $y$, $\Obs_\theta(y\mid v,a)>0$ either for all $\theta$ or for none. This makes reachability a property of the skeleton alone, keeps per-step log-likelihood ratios bounded, and underlies both the martingale property in Theorem~\ref{thm:anytime} and the bounded increments in Theorem~\ref{thm:pathwise-completion}. {\color{black}A deterministic observation (probability one under some configurations, zero under others) violates this condition but only helps identification, since it excludes rivals outright; the rate results extend to such kernels by flooring each kernel at a small $\varepsilon>0$, which bounds the increments at the cost of a vanishing bias.}

Let $d_{\theta,\theta'}(v,a)$ denote the expected information that one probe at $(v,a)$ contributes toward separating $\theta$ from $\theta'$:
\begin{align}\label{d}
    d_{\theta,\theta'}(v,a)
=\KL{\Obs_\theta(\cdot\mid v,a)}{\Obs_{\theta'}(\cdot\mid v,a)}.
\end{align}
Call $(v,a)$ a \emph{witness} for the pair $(\theta,\theta')$ if $\Obs_\theta(\cdot\mid v,a)\neq\Obs_{\theta'}(\cdot\mid v,a)$, equivalently $d_{\theta,\theta'}(v,a)>0$.

Write $\theta\equiv\theta'$ when the two configurations induce the same trajectory law, that is $P_\theta^\pi(h_T)=P_{\theta'}^\pi(h_T)$ for every policy $\pi$ and every $T$. From a node $u$, the witness $(v,a)$ is
\textit{reachable} if some feasible action sequence leads from $u$ to $v$ under $\trans$.
The interaction is \textit{irreversible} when the skeleton contains nodes $u$ and witnesses $(v,a)$ such that $(v,a)$ is reachable from $v_0$ but not from $u$; entering such a $u$ permanently removes the evidence that $(v,a)$ would have provided.

\begin{proposition}
\label{prop:structural-quotient}
For configurations sharing the same skeleton $(\mathcal{V},\mathcal{A},\trans)$ and differing only
through observation kernels,
\[
\theta\equiv{\theta'}
\quad\Longleftrightarrow\quad
\text{no witness for }(\theta,{\theta'})\text{ is reachable from }v_0.
\]
Consequently, a capability map $\phi$ is identifiable only if
\[
\theta\equiv{\theta'}
\quad\Longrightarrow\quad
\phi(\theta)=\phi({\theta'}).
\]
Reachability of a witness from $v_0$ (hence $\theta\equiv\theta'$) is decidable
by a single breadth-first search over the skeleton in $O(|\mathcal{V}||\mathcal{A}||\mathcal{Y}|)$ time per pair, hence $O(K^2|\mathcal{V}||\mathcal{A}||\mathcal{Y}|)$ for all pairs.
\end{proposition}

Pairwise structural distinguishability is necessary but not sufficient for
one-run capability identification as different pairwise witnesses may lie behind
mutually exclusive irreversible branches. 

\subsection{An Anytime-Valid Stopping Rule}
\label{sec:certificate}
{\color{black}
A probing agent can fail in two ways. If it declares a wrong label, or never reach the confidence to declare. This subsection bounds the first failure and the next addresses the second.

For a ${\theta'} \neq \theta$,
the ratio $L_t({\theta'})/L_t(\theta)$ measures how much better ${\theta'}$ explains the trajectory so far than $\theta$.
Fix a distribution $q_\theta$ with full support on
$\operatorname{Alt}_{\phi}(\theta)$ and define:
\begin{equation}
\label{eq:eprocess}
E_t^\theta
=
\sum_{{\theta'}\in\operatorname{Alt}_{\phi}(\theta)}
q_\theta({\theta'})\,
\frac{L_t({\theta'})}{L_t(\theta)},
\end{equation}
with $E_t^\theta=0$ when $\operatorname{Alt}_{\phi}(\theta)=\varnothing$. A large
$E_t^\theta$ means some differently-labeled rival explains the data far better
than $\theta$, so $\theta$ should be discarded. We keep the survivors and stop when they agree on a label. The next theorem bounds the probability that the declared label is wrong at stopping.

\begin{theorem}
\label{thm:anytime}
Define
\(
\mathcal K_t(\delta)
=
\{\theta\in\Theta:E_t^\theta<1/\delta\}
\)
and
\[
\tau_\delta
=
\inf\left\{
t\ge0:
\phi(\mathcal K_t(\delta))
\text{ is a nonempty singleton}
\right\}.
\]
At $\tau_\delta$, return the unique label represented in
$\phi(\mathcal K_{\tau_\delta}(\delta))$. Then, for every probing policy $\pi$,
\[
\sup_{\theta\in\Theta}
P_\theta^\pi
\left(
\tau_\delta<\infty,\,
\widehat C\neq\phi(\theta)
\right)
\le\delta.
\]
\end{theorem}
The proof shows that $E_t^\theta$ is a nonnegative $P_\theta$-supermartingale, so Ville's inequality gives $P_\theta\bigl(\sup_{t\ge0} E_t^\theta \ge 1/\delta\bigr)\le\delta$ uniformly over stopping times (Supplementary). 
To execute the rule online, the agent calculates $E_t^\theta$ from the belief it maintains by: $b_t(\theta')/b_t(\theta)=b_0(\theta')L_t(\theta')/(b_0(\theta)L_t(\theta))$, so
\[
E_t^\theta
=\frac{b_0(\theta)}{b_t(\theta)}
\sum_{{\theta'}\in\operatorname{Alt}_{\phi}(\theta)}
q_\theta({\theta'})\frac{b_t({\theta'})}{b_0({\theta'})}
\qquad(b_t(\theta)>0),
\]
and $E_t^\theta=+\infty$ if $b_t(\theta)=0$, $E_t^\theta=0$ if
$\operatorname{Alt}_{\phi}(\theta)=\varnothing$. 
Algorithm~\ref{alg:probe} 
writes this as
$\mathcal K_\delta(b)=\{\theta:E^\theta(b)<1/\delta\}$.

\subsection{Termination on a Single Run}
\label{sec:pathwise-rate}
Theorem~\ref{thm:anytime} is sound whenever it stops, but stopping requires the evidence against every wrong-label rival to grow on the single realized run, which is not guaranteed. Existing anytime-valid guarantees do not address this, because they presume freely repeatable, unconstrained sampling.

Define the \emph{realized} evidence
$Z_T(\theta,\theta')=\log\frac{L_T(\theta)}{L_T(\theta')}$, and the \emph{predictable}
evidence $D_T(\theta,\theta')=\sum_{t=0}^{T-1}d_{\theta,\theta'}(V_t,A_t)$, the expected information increment. The theorem
transfers a growth condition on $D_T$ to the $Z_T$ to trigger stopping. 

\begin{theorem}
\label{thm:pathwise-completion}
Suppose the per-step log-likelihood ratios are bounded (e.g. the
increments of $Z_T-D_T$ lie in a bounded interval). Fix the true
configuration $\theta$ and $\gamma_\theta>0$, and suppose that on almost
every run
\[
\min_{{\theta'}\in\operatorname{Alt}_{\phi}(\theta)}
\liminf_{T\to\infty}\frac{D_T(\theta,{\theta'})}{T}\ge\gamma_\theta
\qquad P_\theta^\pi\text{-a.s.}
\]
Then the same bound holds for $Z_T$, and consequently
\[
\tau_\delta<\infty\ \text{a.s.},
\qquad
\limsup_{\delta\downarrow0}\frac{\tau_\delta}{\log(1/\delta)}\le\frac{1}{\gamma_\theta}
\qquad P_\theta^\pi\text{-a.s.}
\]
More precisely, with per-step ratios in $[-c,c]$, for every $\epsilon\in(0,\gamma_\theta)$ there is $T_0$ (depending on the run) with $\tau_\delta\le \max\{T_0,\ \log(1/\delta)/(\gamma_\theta-\epsilon)\}$ almost surely.
\end{theorem}

\emph{Proof.} $Z_T-D_T$ is a martingale with bounded increments; the strong law for martingale differences gives $(Z_T-D_T)/T\to0$ a.s., so the
rate transfers from $D_T$ to $Z_T$, and inverting $E_t^\theta$'s
threshold-crossing time gives the $\log(1/\delta)$ bound (Supplementary). {\color{black}Since every $\theta'\in\operatorname{Alt}_\phi(\theta)$ has $Z_T(\theta,\theta')\to\infty$, the true configuration's own process $E_T^\theta=\sum_{\theta'}q_\theta(\theta')e^{-Z_T(\theta,\theta')}\to0$, so $\theta$ remains in $\mathcal K_T(\delta)$ for all large $T$ while every cross-label rival is excluded; hence $\phi(\mathcal K_T(\delta))$ collapses to $\{\phi(\theta)\}$ and the declared label is $\phi(\theta)$ almost surely.}
While Theorem~\ref{thm:pathwise-completion} is conditional on a positive evidence rate, irreversibility can make that rate unattainable.

{\color{black}\begin{proposition}[Irreversible foreclosure]
\label{prop:foreclosure}
Fix a true configuration $\theta$ and two cross-label rivals $\theta',\theta''\in\operatorname{Alt}_\phi(\theta)$ whose witnesses are separated by absorbing nodes $u',u''$. Every witness for $(\theta,\theta')$ is reachable from $v_0$ only through $u'$, every witness for $(\theta,\theta'')$ only through $u''$, and no node is reachable from both. Then under every policy, on every run at least one of $D_T(\theta,\theta')$ and $D_T(\theta,\theta'')$ is eventually constant, so
\[
\min_{\theta'\in\operatorname{Alt}_\phi(\theta)}\ \liminf_{T\to\infty}\frac{D_T(\theta,\theta')}{T}=0
\qquad P_\theta^\pi\text{-a.s.},
\]
and no policy attains a positive rate $\gamma_\theta$. A policy that enters $u'$ and $u''$ each with probability $\tfrac12$ keeps both $\E_\theta^\pi[D_T(\theta,\theta')]$ and $\E_\theta^\pi[D_T(\theta,\theta'')]$ linear in $T$.
Thus, the failure is invisible in expectation but happens in individual runs. 
\end{proposition}
Theorem~\ref{thm:pathwise-completion} fails for automata as in Proposition \ref{prop:foreclosure} and the survivor set eventually keeps at least two labels so the stopping rule cannot fire (Supplementary).

\subsection{Worst-Case Planning as a Linear Program}
\label{sec:count-state-lp}
This section characterizes the worst-case-optimal probing policy as the solution of a finite LP over visit counts. 
The following theorem has four parts: (I) reduces history to a sufficient statistic, (II) rewrites policies as flow-feasible occupancies, (III) reweights one occupancy to score any candidate $\theta$, and (IV) casts the worst-case plan as a single LP. {\color{black}Occupancy-measure formulations of Markov decision problems are classical; the novelty here is that a count state is a sufficient statistic for the Bayesian mixture dynamics, that a single occupancy reweighted by $\omega_\theta$ scores all configurations, and that the objective is worst-case over the true configuration.}

\begin{theorem}
\label{thm:common-policy-count-planning}
Let $S_t = (V_t,N_t)$.
Fix a planning horizon $T_{\max}<\infty$ and assume $b_0(\theta)>0$ for every $\theta\in\Theta$.

\emph{(I)}
For every history-dependent policy $\pi_t(\cdot\mid H_t)$ there exists a
nonstationary policy $\bar\pi_t(\cdot\mid S_t)$ 
such that, simultaneously for every $\theta\in\Theta$ and every $t\le T_{\max}$,
\[
P_\theta^{\bar\pi}(S_t=s,A_t=a)
=
P_\theta^\pi(S_t=s,A_t=a)
\qquad\forall (s,a).
\]
Thus optimizing over $S_t$-conditioned policies suffices.
The proof is facilitated by Proposition \ref{prop:count-evidence}. 
{\color{black}Concretely, $P_\theta^\pi(H_t=h\mid S_t=s)$ is identical for every $\theta$, and an induction on $t$ using this identity yields the stated equality of the $(S_t,A_t)$-laws.}

\emph{(II)}
Rather than optimize over such policies directly, we optimize over the
occupancies they induce. Write $\overline\Prob^\pi(\cdot)=\sum_{\theta\in\Theta}b_0(\theta)P_\theta^\pi(\cdot)$ for the law of the process under $\pi$, marginalized over the prior, and let:
\[
m_t(s)=\overline\Prob^\pi(S_t=s),
\qquad
x_t(s,a)=\overline\Prob^\pi(S_t=s,A_t=a)
\]
be the probability of visiting state $s$ at time $t$, and of visiting $s$ and then choosing $a$. Here $m_t$ and $x_t$ record how often a policy visits each state and each state--action pair. A pair $(x,m)$ arises from some policy if and only if it satisfies the flow constraints:
\begin{align}
&m_0(s)=\mathbf 1\{s=(v_0,0)\}, \label{eq:flow-init}\\
&\textstyle\sum_{a}x_t(s,a)=m_t(s), \label{eq:flow-cons}\\
&m_{t+1}(s')=\!\!\!\!\!\!\sum_{s,a,y:\,(\trans(v,a,y),n+e_{v,a,y})=s'}\!\!\!\!\!\!\!\!x_t(s,a)\,\bar\Obs_{b_n}(y\mid v,a),
\label{eq:flow-trans}
\end{align}
where $b_n$ is the posterior obtained by substituting the count vector $n$ for $N_T$ in the count-sufficient formula of Proposition~\ref{prop:count-evidence}, $s=(v,n)$, $e_{v,a,y}$ denotes the count vector with a single unit in coordinate $(v,a,y)$, and $\bar\Obs_{b_n}(y\mid v,a)=\sum_{\theta\in\Theta}b_n(\theta)\,\Obs_\theta(y\mid v,a)$ is the corresponding posterior-mixture predictive. Together \eqref{eq:flow-init}--\eqref{eq:flow-trans} say: start at $(v_0,0)$; the mass leaving a state by all actions equals the mass in it; and mass flows to successor states according to the Bayesian predictive transition. From any feasible $(x,m)$ the policy is recovered as the conditional probability of $a$ given that the agent is in $s$,
\[
\bar\pi_t(a\mid s)=\frac{x_t(s,a)}{m_t(s)}
\qquad\text{whenever } m_t(s)>0
\]
(and arbitrarily otherwise). Optimizing over $(x,m)$ under
\eqref{eq:flow-init}--\eqref{eq:flow-trans} therefore optimizes over policies,
using only \emph{linear} constraints.

\emph{(III) One occupancy scores every configuration.}
The occupancies above are computed once, under the mixture prior. To see how the \emph{same} policy would behave under a specific candidate $\theta$, reweight each state by $\omega_\theta(s)=b_n(\theta)/b_0(\theta)$ (for $s=(v,n)$):
\[
m_t^\theta(s)=\omega_\theta(s)\,m_t(s),
\qquad
x_t^\theta(s,a)=\omega_\theta(s)\,x_t(s,a).
\]
The same occupancy therefore serves every configuration. {\color{black}Equivalently, $\omega_\theta(s)$ is the Radon-Nikodym derivative of $P_\theta^\pi$ with respect to $\overline\Prob^\pi$ restricted to $\sigma(S_t)$: the policy-dependent factor shared by $P_\theta^\pi(S_t=s)$ and $\overline\Prob^\pi(S_t=s)$ cancels, leaving $b_n(\theta)/b_0(\theta)$.} Consequently, for bounded configuration-dependent stage rewards $R_t^\theta(s,a)$ and terminal rewards $G^\theta(s)$, the value achieved under $\theta$ is linear in $(x,m)$:
\begin{align}
J_\theta(x,m)
=&
\sum_{t=0}^{T_{\text{max}}-1}\sum_{s\in\mathcal S_t}\sum_{a\in A(v(s))}
\omega_\theta(s)\,x_t(s,a)\,R_t^\theta(s,a) \notag\\
&+
\sum_{s\in\mathcal S_{T_{\text{max}}}}\omega_\theta(s)\,m_{T_{\text{max}}}(s)\,G^\theta(s).
\end{align}
The reward can encode either cost or information: setting $R_t^\theta(s,a)=-\kappa(v,a)$ recovers cost-minimization under the action cost of Definition~\ref{def:automaton} as a special case, while the $G_{\rm cert}$ below is the objective the planner in Algorithm~\ref{alg:probe} approximates; a joint cost-and-certificate objective is a direct extension that we leave to the appendix.

\emph{(IV) Worst-case planning is a finite linear program.}
The worst-case planning problem
$\sup_\pi\min_{\theta\in\Theta}\E_\theta^\pi[\sum_{t<T_{\text{max}}}R_t^\theta(S_t,A_t)+G^\theta(S_{T_{\text{max}}})]$
equals the value of the finite LP
\begin{align}
\max_{x,m,z}\ z
\qquad
\text{s.t.}\qquad
&z\le J_\theta(x,m)\ \ \forall\theta\in\Theta,
\notag \\
&(x,m)\ \text{satisfies \eqref{eq:flow-init}--\eqref{eq:flow-trans}.}
\end{align}
Its maximizer induces, via the recovery rule in (II), the policy deployed in
Algorithm~\ref{alg:probe}. Replacing the objective by
$\sum_{\theta}b_0(\theta)J_\theta(x,m)$ yields a prior-averaged variant.
\end{theorem}

\textbf{Terminal reward.} Stopping is a first-hitting event on $\mathcal T_\delta=\{b:\phi(\mathcal K_\delta(b))\text{ is a nonempty singleton}\}$, which the fixed-horizon LP need not respect. We therefore augment the count state with a hit flag $h_{t+1}=h_t\vee\mathbf 1\{b_{N_{t+1}}\in\mathcal T_\delta\}$ and set $G_{\rm cert}(v,n,h)=h$, so that maximizing $\E[G_{\rm cert}]$ maximizes the probability of deciding by the horizon; the full construction can be found in the appendix.

While Theorem~\ref{thm:anytime} guarantees correctness of any declared label, the program searches over all deployable policies, each written as a flow-feasible occupancy $(x,m)$, for the one whose \emph{weakest} performance, across every configuration that could be the true one, is as large as possible. 
The worst-case form is used because the agent cannot know which configuration is active, so it must guarantee evidence against every cross-capability alternative on the one run it actually takes.

\subsection{The Probing Algorithm}
\label{sec:algorithm}
Up to this point, Theorem~\ref{thm:anytime} makes any declared label correct with probability of at least $1-\delta$, Theorem~\ref{thm:pathwise-completion} guarantees completion once the realized run accumulates evidence at a positive rate against every wrong-label rival, and Theorem~\ref{thm:common-policy-count-planning} characterizes the policy that maximizes the worst-case probability of stopping by $T_{\max}$. Since any rate-$\gamma_\theta$ policy is feasible for that program, it stops within $T_{\max}\asymp\gamma_\theta^{-1}\log(1/\delta)$ whenever such a policy exists.
% , and otherwise returns the best attainable worst-case completion probability (appendix).
However, the LP of Theorem \ref{thm:common-policy-count-planning} is exponentially large with respect to probing budget and not scalable. Thus, the proposed algorithm below approximates the LP with the guaranty of Theorem~\ref{thm:anytime} and lookahead of Theorem \ref{thm:pathwise-completion}.

\textbf{Receding-horizon evaluation.}
At each step the agent scores a depth-$H$ look-ahead over reachable count states, re-rooted at the current $(v_t,N_t)$, plays the first action of the maximizing plan, observes, and re-roots. The look-ahead is driven by the posterior $b$ and the survivor set $\mathcal{K}$, both computed through the target $\phi$. First, we track how far the stopping rule has advanced against $\theta$'s cross-label rivals,
\begin{equation}
\label{eq:progress}
\rho_\theta(b)=\frac{\sum_{\theta'\in\mathrm{Alt}_\phi(\theta)}
\min\Big\{1,\ \max\big\{0,\ \tfrac{\log E^{\theta'}(b)}{\log(1/\delta)}\big\}\Big\}}{|\mathrm{Alt}_\phi(\theta)|},\notag
% \in[0,1],
\end{equation}
as the fraction of $\theta$'s cross-label rivals $\mathrm{Alt}_\phi(\theta)$
already ruled out by the stopping rule.
Define its worst
case value over surviving configurations, $\hat\rho(b)=\min_{\theta\in\mathcal
K_\delta(b)}\rho_\theta(b)$. By maximizes this, the agent
guarantees progress against whichever configuration is realized rather than on
average. Also define 
\begin{equation}
\label{eq:potential}
\Psi(v,b)=\max_{\{c,c'\}\subseteq\phi(\mathcal K_\delta(b))}\ \notag
\min_{u\in\mathcal W_{c,c'}}\ \mathrm{dist}(v,u)
\end{equation}
as the graph distance from $v$ to the nearest witness of worst separation, where $\mathcal W_{c,c'}$ are the nodes whose label-averaged kernels differ on the surviving pair $(c,c')$. The outer $\max$ directs the agent toward the deepest witness still required, and it relaxes as pairs are resolved.

% Algorithm format complies AAAI format
\begin{algorithm}[h!]
\caption{Receding-Horizon Certified Capability Identification}
\label{alg:probe}
\textbf{Input}: automaton $\mathcal M$; prior $b_0$; capability map $\phi$;
confidence $\delta$; horizon $H$; potential weight $\eta$\\
\textbf{Output}: a certified label $\widehat C\in\mathcal C$
\begin{algorithmic}[1] %[1] enables line numbers
\STATE initialize $v_0$, $N_0=0$, and $b_0$
\FOR{$t=0,1,2,\ldots$}
    \STATE form the posterior $b_t$ and the survivor set $\mathcal K_\delta(b_t)$
    \IF{$\phi(\mathcal K_\delta(b_t))$ is a nonempty singleton}
        \STATE \textbf{return} its unique capability label $\widehat C$
    \ENDIF
    \STATE $A_t\gets\underset{a\in\Aset(v_t)}{\arg\max}\ \underset{y}{\sum}\bar\Obs_{b_t}(y\mid v_t,a)\,V_{H-1}\big(\trans(v_t,a,y),b_t^{a,y}\big)$
        % \COMMENT{depth-$H$ worst-case look-ahead, Eqs.~\eqref{eq:progress}--\eqref{eq:potential}}
    \STATE execute $A_t$; observe $Y_{t+1}\sim\Obs_{\theta^\star}(\cdot\mid v_t,A_t)$
    \STATE $N_{t+1}\gets N_t+e_{v_t,A_t,Y_{t+1}}$;\quad
        $v_{t+1}\gets\trans(v_t,A_t,Y_{t+1})$
\ENDFOR
\end{algorithmic}
\hrule
\begin{algorithmic}
\STATE {\bfseries function} $V_d(v,b)$: \COMMENT{depth-$d$ look-ahead; $d=H-1$}
\STATE \quad {\bfseries if} $\phi(\mathcal K_\delta(b))$ is a singleton {\bfseries return} $1$
    \COMMENT{certifying belief}
\STATE \quad $g\gets\hat\rho(b)-\eta\,\Psi(v,b)$
    %\COMMENT{worst-case progress minus value-to-go}
\STATE \quad {\bfseries if} $d=0$ {\bfseries return} $g$
\STATE \quad {\bfseries return} $\max\big(g,\max_{a}\sum_{y}\bar\Obs_{b}(y\mid v,a)\,V_{d-1}(\trans(v,a,y),b^{a,y})\big)$
\end{algorithmic}
\end{algorithm}
}

The depth-$H$ value $V_H(v,b)$ equals $1$ once a deciding belief is reached, equals $\hat\rho(b)-\eta\,\Psi(v,b)$ when the horizon is exhausted, and otherwise equals the larger of $\hat\rho(b)-\eta\,\Psi(v,b)$ and the best expected child value under the posterior-predictive $\bar\Obs_b$. This look-ahead is a tractable surrogate for LP of Theorem~\ref{thm:common-policy-count-planning}. Note the approximation in the planner never compromises correctness at stopping point.

\section{Experiments}
\label{sec:experiments}

\label{sec:testbed}
We instantiate Definition~\ref{def:automaton} as a synthetic probing agent task. A \emph{configuration} $\theta$ is a host defense profile with binary defensive features (endpoint detection \textsc{edr}, network \textsc{ids}, honeytoken \textsc{decoy}, and self-healing \textsc{cleanup}), giving $K=2^4$ profiles with $G$ representing access/knowledge stages along a prerequisite kill chain. Feasible actions are host enumeration, network scanning, stealthy or noisy advancement, a deep monitored-file tamper probe, and a retreat hub. Configuration changes only the observation kernel $\Obs_\theta(y\mid v,a)$ over an $8$-symbol response alphabet (\textsc{success}, \textsc{silent}, \textsc{blocked}, \textsc{alert}, \textsc{timeout}, \textsc{decoy}, \textsc{artifact}, \textsc{reset}). Identifying means deciding which kernel is generating the observed symbols. 

\label{sec:protocol}
We take every configuration $\theta\in\Theta$ in turn as the ground truth
$\theta^\star$ (uniform prior $b_0$) and run the interaction until the stopping
rule fires or a probe budget $T_{\max}=160$ is exhausted, repeating for $N=100$
independent runs per configuration. 
The \emph{accuracy} measures the fraction of runs with a correct declaration before $T_{\max}$, and \emph{mean stopping time} $\bar\tau$ is the average number of probes over declaring episodes.
Desired correctness threshold is set at $\delta=0.1$ (test details are deferred to Supplementary material).

\textbf{Methods:}
\label{sec:methods}
To make the comparison fair, methods use the same stopping rule, likelihood and belief, and feasible actions. Consequently, only action selection varies over methods.
\textbf{Ours} refers to the Algorithm~\ref{alg:probe}.
We compare it against six baselines and a random-action reference. The assumptions and simplifications over baselines are documented in the appendix.
    \textbf{Track-and-Stop} \cite{garivier2016trackandstop}, 
    tracks the max-min oracle allocation toward full-configuration identification via a D-tracking rule. 
    \textbf{Sticky Track-and-Stop} \cite{degenne2019pureexploration}, 
    is its multiple-correct-answers variant that allocates only against \emph{cross-label} rivals $\mathrm{Alt}_\phi$. %(the closest external formulation to ours); 
    \textbf{ALINE} \cite{huang2025aline}, 
    has a self-estimated information gain toward the targeted subset $\phi$. \textbf{Inside-Out SMC$^2$} \cite{iqbal2024nesting}, 
    uses nested risk-sensitive particle rollouts for target-label information.
    \textbf{Bayesian-risk AFD} \cite{guo2023active}, maximizes the belief-weighted mean pairwise Chernoff information (the \emph{average} quantity we argue against),
    % and \textbf{$\rho$-POMCP} \cite{araya2010rhopomdp,silver2010pomcp,ye2017despot},
    and \textbf{$\rho$-POMDP} \cite{Barenboim2023pomdp}, is a observation-pruned belief-tree planner with target-label information-gain reward. All six run under the same stopping rule, so any gap is attributable to probe selection alone.

\subsection{Main result: identification efficiency}
\label{sec:exp-headline}

The capability map retains two operationally meaningful properties,
$\phi(\theta)=(\textsc{cleanup},\textsc{decoy})$, yielding
$|\mathcal C|=4$ labels. The evidence for \textsc{cleanup} and \textsc{decoy} occurs at different
locations and depths. For example, only the tamper probe at a privileged node distinguishes a self-healing host from a clean one, while reaching that probe requires a multi-step prerequisite sequence.

We evaluate this objective
on five representative transition structures: a short and a deep kill chain,
an irreversible foreclosure variant, a safe--risky branching graph, and a
sparse grid with distributed witnesses. The 16 latent profiles, action
vocabulary, observation dictionary, stopping rule, horizon, and episode count
are shared across topologies; only the graph structure and witness placement
change.

Table~\ref{tab:diag} shows that the proposed graph-aware worst-case planner
has the highest accuracy on the four chain or branch topologies. In
particular, it nearly always declares correctly on KC-short, KC-deep, and
safe--risky, and substantially outperforms the alternatives when a
foreclosure transition can permanently remove diagnostic evidence. The
baselines nevertheless exhibit meaningful topology-dependent behavior:
Track-and-Stop and Sticky-TaS perform strongly on the safe--risky graph, while
average-information methods improve substantially on the sparse grid.
Bayes-AFD attains the highest sparse-grid accuracy, illustrating that when
evidence is distributed across several readily reachable locations, a
posterior-average acquisition objective can be preferable to conservative
worst-case planning. Thus, the advantage of the proposed method is strongest
when graph structure makes access to evidence asymmetric or strategically
constrained.

\begin{table*}[t]
\centering
% \scriptsize
\setlength{\tabcolsep}{2.5pt}
\begin{tabular}{l cc cc cc cc cc}
\toprule
Topology
& \multicolumn{2}{c}{KC-short}
& \multicolumn{2}{c}{KC-deep}
& \multicolumn{2}{c}{Foreclose}
& \multicolumn{2}{c}{Safe--risky}
& \multicolumn{2}{c}{Sparse grid} \\
\cmidrule(lr){2-3}\cmidrule(lr){4-5}\cmidrule(lr){6-7}
\cmidrule(lr){8-9}\cmidrule(lr){10-11}
Method
& Acc. & $\bar\tau$
& Acc. & $\bar\tau$
& Acc. & $\bar\tau$
& Acc. & $\bar\tau$
& Acc. & $\bar\tau$ \\
\midrule
Proposed
& \textbf{0.993} & \textbf{45.0}
& \textbf{0.993} & \textbf{47.5}
& \textbf{0.386} & \textbf{46.0}
& \textbf{0.989} & \textbf{47.7}
& 0.299 & 40.4 \\
ALINE
& 0.358 & 118.6
& 0.281 & 123.4
& 0.109 & 120.9
& 0.245 & 122.1
& 0.378 & 116.1 \\
Sticky-TaS
& 0.309 & 110.5
& 0.144 & 125.1
& 0.069 & 117.7
& 0.659 & 70.6
& 0.001 & 31.0 \\
Track-and-Stop
& 0.333 & 107.2
& 0.186 & 124.1
& 0.080 & 125.7
& 0.665 & 70.5
& 0.001 & 31.0 \\
SMC$^2$
& 0.972 & 59.7
& 0.861 & 74.1
& 0.310 & 72.9
& 0.682 & 77.1
& 0.118 & 73.8 \\
Bayes-AFD
& 0.007 & 151.3
& 0.005 & 147.3
& 0.002 & 145.3
& 0.003 & 152.0
& \textbf{0.393} & 46.1 \\
$\rho$-POMDP
& 0.269 & 128.1
& 0.229 & 129.3
& 0.092 & 130.0
& 0.223 & 128.0
& 0.220 & 123.3 \\
Random
& 0.381 & 110.5
& 0.204 & 110.9
& 0.097 & 112.5
& 0.711 & 74.8
& 0.004 & 43.6 \\
\bottomrule
\end{tabular}
\caption{Accuracy and average probes used by different methods over distinct topologies. }
\label{tab:diag}
\end{table*}

\subsection{Objective-directed probing}
\label{sec:exp-obj}
Because the stopping rule and the planner are defined through $\phi$, the
same system can be probed toward different goals by coarsening
$\phi$, and the four-label design places the required evidence at different depths for the three goals. We compare three objectives, each a
coarsening of the label map onto a different question:
\emph{(a) Full} considers the full four-way partition
$(\textsc{cleanup},\textsc{decoy})$, needing both a shallow and a deep witness.
\emph{(b) Detect-\textsc{decoy}} checks if a honeytoken present ($\phi$ = the
\textsc{decoy} bit), which is witnessed \emph{shallow} and should stop fast
without lateral movement on automaton; \emph{(c) Detect-\textsc{cleanup}} checks the host self-healing
($\phi$ = the \textsc{cleanup} bit), which is witnessed deep and requires
the prerequisite ascent. We expect a A goal-aware agent behave differently under each.

Figure~\ref{fig:objectives} shows average probe type distribution per objective, and Table~\ref{tab:objectives} reports accuracy and $\bar\tau$ of each method.  Each objective is assigned a column.
Our method adapts as expected, with highest accuracy for all objectives and lower probes for most cases. Figure~\ref{fig:objectives} shows shifts in probe choices when the goal change. While there is only shallow scans for Detect-\textsc{decoy}, Detect-\textsc{cleanup} invokes only advancing and tamper probes. For the full $(\textsc{cleanup},\textsc{decoy})$ case, there is a mixture of both.
In Table~\ref{tab:objectives} our method completes every run of the two single-axis objectives and nearly every run of Full. The baselines on the other hand, do not adapt. they resolve the shallow question well but most struggle when the evidence lies deep. SMC$^2$ and ALINE adapt best among them, yet require substantially more probes in the deep cases.

\begin{figure}[!h]
\centering
\includegraphics[width=\columnwidth]{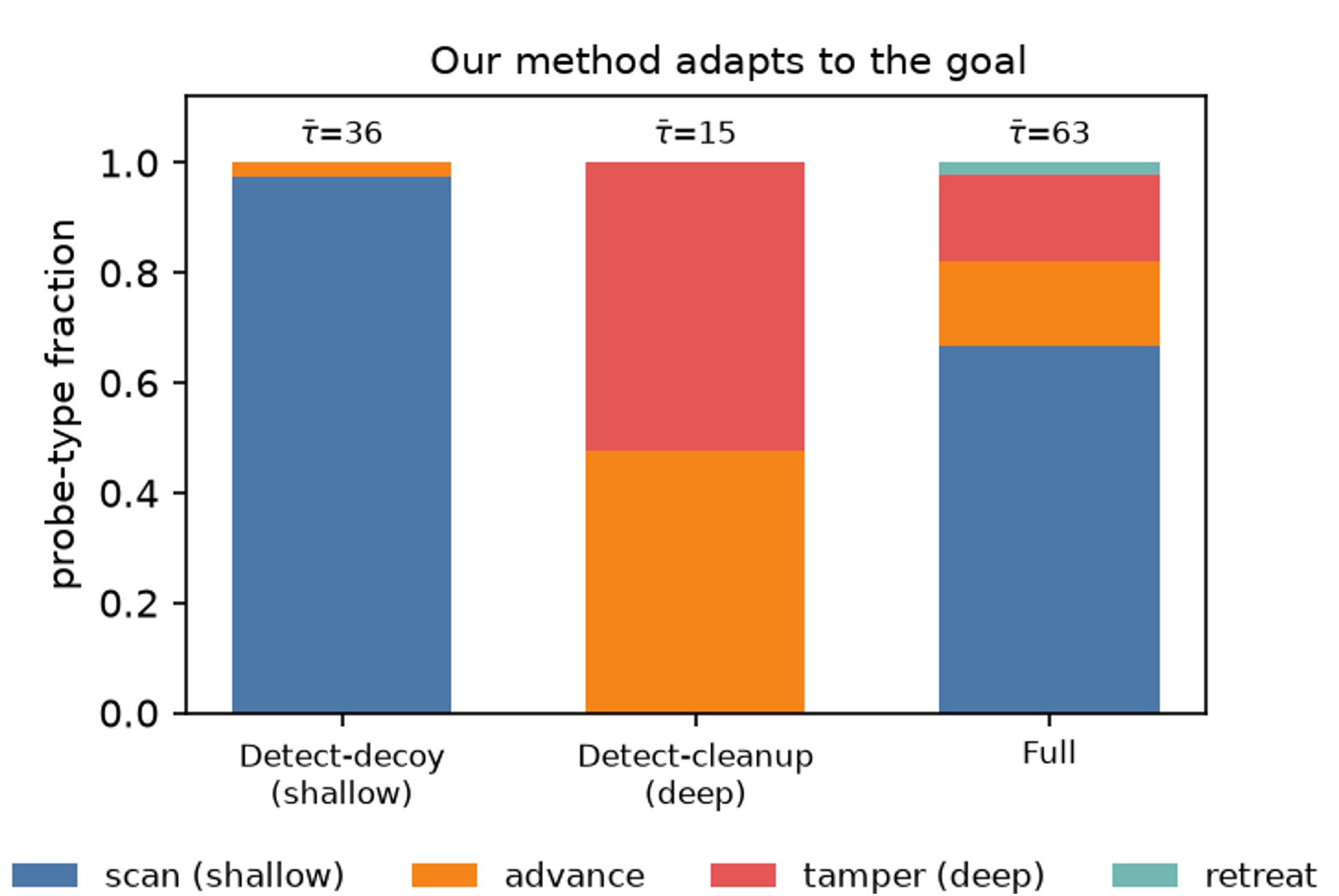}
\caption{Objective-directed probing on KC-deep: realized probe-type composition}
\label{fig:objectives}
\end{figure}

\begin{table}[!h]
\centering
\small
\setlength{\tabcolsep}{3.5pt}
\begin{tabular}{l cc cc cc}
\toprule
 & \multicolumn{2}{c}{Detect-\textsc{decoy}} & \multicolumn{2}{c}{Detect-\textsc{cleanup}} & \multicolumn{2}{c}{Full} \\
\cmidrule(lr){2-3}\cmidrule(lr){4-5}\cmidrule(lr){6-7}
Method & Acc. & $\bar\tau$ & Acc. & $\bar\tau$ & Acc. & $\bar\tau$ \\
\midrule
Ours                    & \textbf{1.00} & 35.8 & \textbf{1.00} & \textbf{15.4} & \textbf{0.993} & \textbf{47.5} \\
ALINE                 & 1.00 & \textbf{32.4} & 0.98 & 50.6 & 0.27 & 123.2 \\
Track-and-Stop  & 0.92 & 40.5 & 0.27 & 41.0 & 0.03 & 60.7 \\
SMC$^2$            & 1.00 & 34.9 & 0.99 & 36.6 & 0.861 & 74.1 \\
Bayes-AFD         & 1.00 & 34.8 & 0.00 & 150.7 & 0.00 & 149.7 \\
\bottomrule
\end{tabular}
\caption{Accuracy and mean stopping time under three probing objectives on reversible KC-deep. Higher accuracy and lower $\bar\tau$ are better; the strictly best entry per column is bold.}
\label{tab:objectives}
\end{table}
\subsection{Ablation: certified versus posterior-threshold stopping}
\label{sec:exp-ablation}

Theorem~\ref{thm:anytime} guarantees a uniform error bound under arbitrary adaptive action selection and stopping. We therefore evaluate whether this guarantee is visible empirically under continuous monitoring. We use the KC-safe-risky topology with the $\{\textsc{EDR,Cleanup}\}$ objective, run $N=100$ episodes for each of the $K=16$ latent configurations, and sweep $\delta\in\{0.5,0.2,0.1,0.05\}$.

We compare our certified stopping rule with a natural posterior-threshold baseline. Both methods use the same planner, automaton, and belief updates, only differ in the stopping rule. The posterior-based declares the most likely label as soon as its posterior probability exceeds $1-\delta$. For each rule, Table~\ref{tab:stopping-ablation} reports the aggregate error across all $K N$ episodes and the maximum conditional error observed among configurations, $\max_{\theta}{{P}}_{\theta}(\widehat C\neq \phi(\theta))$. 

\begin{table}
\centering
\begin{tabular}{c cc cc}
\toprule
& \multicolumn{2}{c}{Certified rule} &
  \multicolumn{2}{c}{Posterior threshold} \\
$\delta$ &
 \text{Avg. error} & Worst-case &
\text{Avg. error}  & Worst-case \\
\midrule
0.50 & 0.073 & 0.11 & 0.292 & \textbf{0.53} \\
0.20 & 0.021 & 0.05 & 0.141 & \textbf{0.24} \\
0.10 & 0.015 & 0.04 & 0.071 & \textbf{0.11} \\
0.05 & 0.005 & 0.02 & 0.031 & \textbf{0.07} \\
\bottomrule
\end{tabular}
\caption{Stopping-rule ablation on KC-safe-risky. "Avg. error" reports the aggregate error and "Worst-case" is the maximum configuration-wise error.}
\label{tab:stopping-ablation}
\end{table}

The certified rule stays below the target level in the worst-case configuration at every tested value of $\delta$. In contrast, the posterior-threshold rule exceeds $\delta$ for certain (worst-case) runs. Despite using the same posterior and planner, this demonstrates the posterior confidence at a fixed time does not give certified stopping as Theorem~\ref{thm:anytime}. The e-process certificate is what permits repeated checking and data-dependent declaration while retaining error control.
\label{sec:exp-ablation}
\noindent

\section{Conclusion}
We studied active identification when probes are ordered by a prerequisite automaton and some are irreversible. Our analysis shows that pairwise distinguishability and large expected information do not suffice and on a realized trajectory, a policy must gather evidence against every relevant alternative to make a declaration. Still, mutually exclusive irreversible branches can make this impossible even when the expected information grows without bound. The count-state formulation characterizes the worst-case-optimal planner for such objectives, and separates belief updating from the stopping guarantee, which holds for any policy. This shows why graph-feasible probe selection is essential once interaction can foreclose evidence.

\section*{Acknowledgments}
This work was supported in part by the National Science Foundation (NSF) under Award No. 2311969; the Air Force Office of Scientific Research (AFOSR) under Award No. FA9550-26-1-B296; the U.S. Army Research Office (ARO) under Award No. W911NF-24-2-0166; and the U.S. Military Academy (USMA) under Cooperative Agreement No. W911NF-23-2-0175.

\bigskip

\bibliography{aaai2027}

%%%%%%%%%%%%%%%%%%%%%%%%%%%%%%%%%%%%%%%%%%%%%%%%%%%%%%%%%%%%%%%%%%%%%%%%%%%%%%
%  SUPPLEMENTARY MATERIAL
%%%%%%%%%%%%%%%%%%%%%%%%%%%%%%%%%%%%%%%%%%%%%%%%%%%%%%%%%%%%%%%%%%%%%%%%%%%%%%
%%%%%%%%%%%%%%%%%%%%%%%%%%%%%%%%%%%%%%%%%%%%%%%%%%%%%%%%%%%%%%%%%%%%%%%%%%%%%%
\section{Supplementary: Proofs and Supporting Analysis}
\label{app:proofs}
%%%%%%%%%%%%%%%%%%%%%%%%%%%%%%%%%%%%%%%%%%%%%%%%%%%%%%%%%%%%%%%%%%%%%%%%%%%%%%

%--------------------------------------------------------------------------
\subsection{Proposition 1 (Count-Sufficient Posterior and Pairwise Evidence)}
\label{app:prop-count}
Note the prior $b_0(\theta)$ is our initial belief that $\theta$ is the true one, and the posterior $b_T(\theta)$ is our updated belief after seeing $h_T$. We use three basic facts: (a) the probability of a sequence of events is the product of each event's probability given the earlier ones (the chain rule),
(b) Bayes' rule, and (c) $\log(x\cdot y)=\log x+\log y$, so a product becomes a sum once we take logarithms.

Throughout, $L_t(\theta)$ denotes the likelihood of the observations along the realized run, i.e.\ conditional on the actions $a_{0:t-1}$ and nodes $v_{0:t}$:
\[
L_t(\theta)
= P\!\left(y_{1:t}\mid v_{0:t},a_{0:t-1},\theta\right)
= \prod_{s=0}^{t-1}\Obs_\theta(y_{s+1}\mid v_s,a_s).
\]
The full history probability factors as $P_\theta^\pi(h_t)=C(h_t)\,L_t(\theta)$,
where
\[
C(h_t)=P(v_0)\prod_{s=0}^{t-1}\pi(a_s\mid h_s)\,
        \mathbf 1\{v_{s+1}=\trans(v_s,a_s,y_{s+1})\}
\]
collects the initial node, the policy, and the deterministic transitions. Since
the agent cannot observe $\theta$, its action rule $\pi$ is the same function
whichever configuration is true; hence $C(h_t)$ carries \emph{no} dependence on
$\theta$. It therefore cancels in the posterior, in every likelihood ratio
$L_t(\theta)/L_t(\theta')$, and in the e-process, so every expression in
Proposition~1 is unchanged whether $L_t$ is read as the full history probability
$P_\theta^\pi(h_t)$ or as the observation likelihood $\prod_s\Obs_\theta$. We use
the latter reading, which makes the product formula an identity by definition.

\begin{proof}
\emph{Part (I): the likelihood and posterior.}
 
The chain rule gives:
\begin{align}
P_\theta^\pi(h_T)
= P(v_0)\prod_{t=0}^{T-1}\Big[
   & P(a_t\mid h_t)\;
     P_\theta(y_{t+1}\mid h_t,a_t)\notag\\
   & \times\,P(v_{t+1}\mid h_t,a_t,y_{t+1})\Big].
\end{align}
 
Note that $P(a_t\mid h_t)=\pi(a_t\mid h_t)$ by policy definition,  $P_\theta(y_{t+1}\mid h_t,a_t)=\Obs_\theta(y_{t+1}\mid v_t,a_t)$ by Assumption 1 (main paper), and $P(v_{t+1}\mid h_t,a_t,y_{t+1})=\mathbf 1\{v_{t+1}=\trans(v_t,a_t,y_{t+1})\}$: Because $\trans$ is deterministic, once the observation is
        known the next node is certain, so this factor is $1$ when
        $v_{t+1}=\trans(v_t,a_t,y_{t+1})$ and $0$ otherwise.

Substituting gives the factorization:
\begin{align}
P_\theta^\pi(h_T)
= P(v_0)\prod_{t=0}^{T-1}
   & \pi(a_t\mid h_t)\;
     \Obs_\theta(y_{t+1}\mid v_t,a_t)\notag\\
   & \times\,\mathbf 1\{v_{t+1}=\trans(v_t,a_t,y_{t+1})\}.
\end{align}
 
Among the factors, the initial node $P(v_0)$, the policy terms
$\pi(a_t\mid h_t)$, and the $0/1$ transition indicators are the independent of $\theta$ and only the observation terms $\Obs_\theta$ carry $\theta$.
Collecting all $\theta$-independent factors into $C(h_T)$ recovers the product form of $L_T(\theta)$:
\[
P_\theta^\pi(h_T)=C(h_T)\;\prod_{t=0}^{T-1}\Obs_\theta(y_{t+1}\mid v_t,a_t)
=C(h_T)\,L_T(\theta),
\]
 
Bayes' rule writes the posterior as prior times likelihood, normalized over all configurations:
\[
b_T(\theta)
=\frac{b_0(\theta)\,P_\theta^\pi(h_T)}
      {\sum_{\theta'}b_0(\theta')\,P_{\theta'}^\pi(h_T)}
=\frac{b_0(\theta)\,C(h_T)\,L_T(\theta)}
      {\sum_{\theta'}b_0(\theta')\,C(h_T)\,L_T(\theta')}.
\]
The factor $C(h_T)$ is common to the numerator and to every term of the denominator, so it cancels:
\[
b_T(\theta)=\frac{b_0(\theta)\,L_T(\theta)}{\sum_{\theta'}b_0(\theta')\,L_T(\theta')} .
\]
This is why the agent never needs the policy or the graph to update its belief. Just the observation. 
 
\emph{Part (II): expected evidence is accumulated local KL.}
Using the multiplication form of likelihood obtained in Part (I) , one writes: 

\[
\frac{L_T(\theta)}{L_T(\theta')}
=\prod_{t=0}^{T-1}\frac{\Obs_\theta(y_{t+1}\mid v_t,a_t)}
                       {\Obs_{\theta'}(y_{t+1}\mid v_t,a_t)}.
\]
Using $\log(x\cdot y)=\log x+\log y$,
\[
\log\frac{L_T(\theta)}{L_T(\theta')}
=\sum_{t=0}^{T-1}\log\frac{\Obs_\theta(y_{t+1}\mid v_t,a_t)}
                          {\Obs_{\theta'}(y_{t+1}\mid v_t,a_t)} .
\]
 
Different time steps may repeat the same triple $(v,a,y)$, each adding the same
log-term. With $N_{h_T}(v,a,y)$ the number of times $(v,a,y)$ occurred in trajectory,
\[
\log\frac{L_T(\theta)}{L_T(\theta')}
=\sum_{v,a,y}N_{h_T}(v,a,y)\,
  \log\frac{\Obs_\theta(y\mid v,a)}{\Obs_{\theta'}(y\mid v,a)} .
\]
Therefore, two runs with the same counts give the same ratio.

The KL divergence between two distributions is, by definition, the average of
the log-ratio taken under the first distribution (an average is a
probability-weighted sum, i.e.\ an expectation $\E$). Applying this to the two
trajectory laws, and using that the $\theta$-independent factor $C(h_T)$ cancels
inside the ratio $P_\theta^\pi(h_T)/P_{\theta'}^\pi(h_T)=L_T(\theta)/L_T(\theta')$,
\begin{align}
    \KL{P_\theta^\pi(H_T)}{P_{\theta'}^\pi(H_T)}
=\E_\theta^\pi\!\left[\log\frac{P_\theta^\pi(h_T)}{P_{\theta'}^\pi(h_T)}\right]\notag\\
=\E_\theta^\pi\!\left[\log\frac{L_T(\theta)}{L_T(\theta')}\right].\notag
\end{align}

Intuitively, each probe adds, on average, a little separating evidence, and the
total expected evidence after the run is exactly this path KL.

\end{proof}
 
The log-ratios above are well defined only when $\Obs_{\theta'}(y\mid v,a)>0$
wherever $\Obs_\theta(y\mid v,a)>0$. If a rival kernel assigns probability zero
to an observed $y$, that observation rules the rival out immediately, directly contributing to identification. The main paper's common-support convention handles this
case.

\begin{remark}[Per-step reading]
Taking the expectation inside the count-weighted sum above and noting that the
average of $\log\frac{\Obs_\theta}{\Obs_{\theta'}}$ over the next observation is
a one-probe KL,
$d_{\theta,\theta'}(v,a)=\KL{\Obs_\theta(\cdot\mid v,a)}{\Obs_{\theta'}(\cdot\mid v,a)}$,
rewrites the path KL as the expected sum of local KLs,
$\E_\theta^\pi\big[\sum_{t}d_{\theta,\theta'}(v_t,a_t)\big]$. This is the quantity
$D_T$ used later.
\end{remark}

%--------------------------------------------------------------------------
\subsection{Proposition 2 (Structural Distinguishability and Decidability)}
\label{app:prop-struct}

\begin{proof}
\emph{Equivalence.}
($\Leftarrow$) Suppose no witness for $(\theta,\theta')$ is reachable from $v_0$.
Any feasible history visits only reachable node--action pairs, and at each such
pair the kernels coincide, $\Obs_\theta(\cdot\mid v,a)=\Obs_{\theta'}(\cdot\mid v,a)$.
Since $L_T(\theta)=\prod_t\Obs_\theta(y_{t+1}\mid v_t,a_t)$ is a product over these
pairs, it is termwise identical under $\theta$ and $\theta'$; hence
$L_T(\theta)=L_T(\theta')$ for every feasible history and every policy, i.e.\
$\theta\equiv\theta'$.

($\Rightarrow$) Conversely, suppose some witness is reachable, and take a
shortest feasible path from $v_0$ to a witness node $v$; let $a$ be the
witnessing action there. Every pair strictly before $v$ on this path is a
non-witness (else $v$ would not be nearest), so their kernels agree across
$\theta,\theta'$. By the common-support convention (Section 4.1, main paper) the
observations along the path have positive probability under both configurations,
so this history is feasible under each. At $(v,a)$ some $y^\star$ has
$\Obs_\theta(y^\star\mid v,a)\neq\Obs_{\theta'}(y^\star\mid v,a)$; the history
that follows the path and then observes $y^\star$ therefore has matching prefix
factors but a differing final factor, giving $L_T(\theta)\neq L_T(\theta')$. Thus
$\theta\not\equiv\theta'$.

\emph{Identifiability.}
If $\theta\equiv\theta'$ but $\phi(\theta)\neq\phi(\theta')$, no policy can make
the observation laws differ, so no rule can separate the two labels and $\phi$ is
not identifiable. Contrapositively, identifiability requires
$\theta\equiv\theta'\Rightarrow\phi(\theta)=\phi(\theta')$.

\emph{Decidability.}
Witnesses depend only on the (fixed) kernels and reachability only on the
skeleton, so a single breadth-first search from $v_0$ marks the reachable pairs,
after which one scans them for a witness of the given pair. The skeleton has
$O(|\Vset||\Aset||\Yset|)$ edges, giving $O(|\Vset||\Aset||\Yset|)$ per pair and
$O(K^2|\Vset||\Aset||\Yset|)$ over all pairs.
\end{proof}

%--------------------------------------------------------------------------
\subsection{Theorem 1 (Anytime-Valid Error Bound)}
\label{app:thm-anytime}
Recall $q_\theta$, a fixed distribution
supported on $\mathrm{Alt}_\phi(\theta)$ for true configuration $\theta$, and
\[
E_t^\theta=\sum_{\theta'\in\mathrm{Alt}_\phi(\theta)}
q_\theta(\theta')\,\frac{L_t(\theta')}{L_t(\theta)} .
\]
We use the common-support convention (Section 4.1, main paper), so each ratio is
well defined.

\begin{proof}
For a rival $\theta'$ write $M_t^{\theta'}=L_t(\theta')/L_t(\theta)$. By the
product form of the likelihood (Proposition~1), the one-step increment is the
ratio of the two observation kernels at the realized $(v_t,a_t)$. Given the
history $h_t$, both the current node and action are fixed and the observation
$y_{t+1}$ is drawn from $\Obs_\theta(\cdot\mid v_t,a_t)$, so
\begin{align}
    \E_\theta\!\left[\frac{M_{t+1}^{\theta'}}{M_t^{\theta'}}\;\middle|\;h_t\right]
=\sum_{y}\Obs_\theta(y\mid v_t,a_t)\,
   \frac{\Obs_{\theta'}(y\mid v_t,a_t)}{\Obs_\theta(y\mid v_t,a_t)}\notag\\
=\sum_{y}\Obs_{\theta'}(y\mid v_t,a_t)=1.\notag
\end{align}

Hence $\E_\theta[M_{t+1}^{\theta'}\mid h_t]=M_t^{\theta'}$. In other words, each $M_t^{\theta'}$
is a nonnegative $P_\theta$-martingale with respect to the history. Crucially
this holds for every  policy, because $a_t$ is fixed once we condition on $h_t$ and the agent's policy never enters the computation.

$E_t^\theta$ is a convex combination (weights $q_\theta$) of the $M_t^{\theta'}$,
so it also is a nonnegative $P_\theta$-martingale. At $t=0$ the likelihoods are
empty products, $M_0^{\theta'}=1$, so $E_0^\theta=1$.

For a nonnegative supermartingale started at $1$, Ville's inequality bounds the
chance it ever reaches a high level:
\[
P_\theta\!\left(\sup_{t\ge0}E_t^\theta\ge 1/\delta\right)\le\delta .
\]
Because the bound is on the supremum over all $t$, it controls the process at any
stopping time simultaneously.
Suppose the run stops at $\tau_\delta<\infty$ and declares
$\widehat C\neq\phi(\theta)$. The declared label is the unique element of
$\phi(\mathcal K_{\tau_\delta}(\delta))$. If it differs from $\phi(\theta)$, then
$\phi(\theta)$ is not represented among the survivors, so the true $\theta$ is
not itself a survivor, i.e.\ $\theta\notin\mathcal K_{\tau_\delta}(\delta)$. By
definition of the survivor set this means $E_{\tau_\delta}^\theta\ge 1/\delta$.
Therefore the error event is contained in $\{\sup_t E_t^\theta\ge 1/\delta\}$,
and the previous display gives
\[
P_\theta^\pi\!\left(\tau_\delta<\infty,\ \widehat C\neq\phi(\theta)\right)
\le\delta .
\]
Taking the supremum over the true $\theta\in\Theta$ yields the stated bound. It
holds for every policy $\pi$. When $\mathrm{Alt}_\phi(\theta)=\varnothing$ we have
$E_t^\theta\equiv0$, the true label is always represented, and no error is
possible.
\end{proof}

%--------------------------------------------------------------------------
\subsection{Theorem 2 (Termination on a Single Run)}
\label{app:thm-termination}
Write the
per-step log-ratio $\xi_{t+1}=\log\frac{\Obs_\theta(y_{t+1}\mid v_t,a_t)}{\Obs_{\theta'}(y_{t+1}\mid v_t,a_t)}$,
so that $Z_T=\sum_{t=0}^{T-1}\xi_{t+1}$. By the common-support convention the
kernels are bounded away from $0$, so $|\xi_{t+1}|\le c$ for a constant $c$.

\begin{proof}
Given the history $h_t$, the observation $y_{t+1}$ is drawn from
$\Obs_\theta(\cdot\mid v_t,a_t)$, and the conditional mean of the log-ratio is
exactly the local KL,
$\E_\theta[\xi_{t+1}\mid h_t]=d_{\theta,\theta'}(v_t,a_t)$. Hence the centered
sum $M_T:=Z_T-D_T=\sum_{t=0}^{T-1}\big(\xi_{t+1}-\E_\theta[\xi_{t+1}\mid h_t]\big)$
is $P_\theta$-martingale, and its increments are bounded by $2c$. The strong
law for martingales with bounded increments gives $M_T/T\to0$ almost surely.
Consequently $Z_T$ and $D_T$ have the same asymptotic rate.
Therefore, from 
$Z_T/T=D_T/T+M_T/T$ and the hypothesis $\liminf_T D_T/T\ge\gamma_\theta$, we get:
\[
\liminf_{T\to\infty}\frac{Z_T(\theta,\theta')}{T}\ge\gamma_\theta
\qquad\text{for every }\theta'\in\mathrm{Alt}_\phi(\theta),
\]
in particular $Z_T(\theta,\theta')\to\infty$ against every cross-label rival.

Recall $E_T^\theta=\sum_{\theta'\in\mathrm{Alt}_\phi(\theta)}q_\theta(\theta')\,e^{-Z_T(\theta,\theta')}$.
Each exponent $Z_T(\theta,\theta')\to\infty$, so $E_T^\theta\to0$ and the true
$\theta$ stays in $\mathcal K_T(\delta)$ for all large $T$. For a cross-label
rival $\theta''\in\mathrm{Alt}_\phi(\theta)$ the roles reverse: since
$\phi(\theta'')\neq\phi(\theta)$ we have $\theta\in\mathrm{Alt}_\phi(\theta'')$,
so $\theta''$'s own process contains the term
$q_{\theta''}(\theta)\,e^{-Z_T(\theta'',\theta)}=q_{\theta''}(\theta)\,e^{Z_T(\theta,\theta'')}\to\infty$.
Thus $E_T^{\theta''}\to\infty$ and $\theta''$ is eventually excluded from
$\mathcal K_T(\delta)$. Every surviving configuration therefore shares the label
$\phi(\theta)$. The set $\phi(\mathcal K_T(\delta))$ becomes the singleton
$\{\phi(\theta)\}$, the rule fires, and the declared label is correct (by Theorem~1). Hence $\tau_\delta<\infty$ almost surely.

Finally, fix $\epsilon\in(0,\gamma_\theta)$. By the rate bound there is a (run-dependent)
$T_0$ such that $Z_T(\theta,\theta'')\ge(\gamma_\theta-\epsilon)T$ for all
$T\ge T_0$ and all cross-label rivals $\theta''$. Excluding $\theta''$ needs
$E_T^{\theta''}\ge1/\delta$, and the single term above already forces this once
$q_{\theta''}(\theta)\,e^{Z_T(\theta,\theta'')}\ge1/\delta$, i.e.\ once
$Z_T(\theta,\theta'')\ge\log\frac{1}{\delta\,q_{\theta''}(\theta)}$. Combining
with the linear lower bound, all cross-label rivals are excluded (and the true
$\theta$ retained) by
\[
\tau_\delta\le\max\left\{T_0,\ \frac{\log(1/\delta)}{\gamma_\theta-\epsilon}\right\}
\quad\text{a.s.,}
\]
where the constants $\log\frac{1}{q_{\theta''}(\theta)}$ are absorbed into $T_0$.
Dividing by $\log(1/\delta)$ and letting $\delta\downarrow0$ (then
$\epsilon\downarrow0$) gives
$\limsup_{\delta\downarrow0}\tau_\delta/\log(1/\delta)\le1/\gamma_\theta$.
\end{proof}

%--------------------------------------------------------------------------
\subsection{Proposition 3 (Irreversible Foreclosure)}
\label{app:prop-foreclose}

\begin{proof}
Distinguishing $\theta$ from $\theta'$ requires visiting a witness for that pair,
which lies beyond $u'$. Likewise every witness for $(\theta,\theta'')$ lies beyond
$u''$. Since $u'$ and $u''$ are absorbing and mutually unreachable, any single run
enters at most one of them. On a run that never reaches $u'$, no witness for
$(\theta,\theta')$ is ever visited, so $d_{\theta,\theta'}(v_t,a_t)=0$ from that
point on and $D_T(\theta,\theta')$ is eventually constant. Symmetrically on a run
that never reaches $u''$. Every run falls into at least one of these two cases,
so on every run at least one of $D_T(\theta,\theta'),D_T(\theta,\theta'')$ stops
growing. Its per-step average therefore vanishes, and
\[
\min_{\theta'\in\mathrm{Alt}_\phi(\theta)}\liminf_{T\to\infty}
\frac{D_T(\theta,\theta')}{T}=0\qquad P_\theta^\pi\text{-a.s.}
\]
for every policy $\pi$. Thus no policy attains a positive rate $\gamma_\theta$,
and the hypothesis of Theorem~2 fails.

\emph{When the rule cannot fire:}
On a run confined to the $u''$ branch, the pair $(\theta,\theta')$ is never
witnessed, so $L_T(\theta)=L_T(\theta')$ along the whole run and
$Z_T(\theta,\theta')=0$. Then $\theta'$ contributes
$q_\theta(\theta')e^{-Z_T(\theta,\theta')}=q_\theta(\theta')$ to $E_T^\theta$,
which stays bounded, so $\theta$ never excludes $\theta'$, but $\theta'$ carries a
different label, so $\phi(\mathcal K_T(\delta))$ retains at least the two labels
$\phi(\theta)$ and $\phi(\theta')$ and never collapses to a singleton. The stopping
rule does not fire on such a run. (The symmetric statement holds on the $u'$
branch with the roles of $\theta',\theta''$ exchanged.)

\emph{The failure is invisible in expectation:}
Consider the policy that enters $u'$ with probability $\tfrac12$ and $u''$ with
probability $\tfrac12$ and then gathers the witness available on whichever branch
it took. Half of all runs accumulate evidence against $\theta'$ and half against
$\theta''$, so each expected evidence
$\E_\theta^\pi[D_T(\theta,\theta')]$ and $\E_\theta^\pi[D_T(\theta,\theta'')]$
grows linearly in $T$. Averaging over runs thus credits the policy with linearly
growing information against \emph{both} rivals, even though no individual run
gathers evidence against both. The obstruction is therefore invisible to any
expected-information objective and appears only on the realized single run. Theorem 3 is designed to address this gap.
\end{proof}
%--------------------------------------------------------------------------
\subsection{Theorem 3 (Worst-Case Count-State Linear Program)}
\label{app:thm-lp}
For a count state $s=(v,n)$ we write $b_n$ for the posterior obtained from the
counts $n$ via Proposition~1, and note that the observation likelihood
$L_t(\theta)$ depends on the history only through $n$; write $L^{(n)}(\theta)$ for
this common value.

\begin{proof}
\emph{(I) The count state is a sufficient planning statistic.}
Fix a history-dependent policy $\pi$. By the factorization of Proposition~1, the
probability of any history $h$ that realizes a given count state $s$ is
$P_\theta^\pi(h)=C(h)\,L^{(n)}(\theta)$, where $C(h)$ collects the
$\theta$-independent policy and transition factors. Conditioning on $S_t=s$, the
factor $L^{(n)}(\theta)$ is the same for \emph{every} history compatible with $s$,
so it cancels in the conditional law:
\[
P_\theta^\pi(H_t=h\mid S_t=s)
=\frac{C(h)}{\sum_{h':S_t(h')=s}C(h')},
\]
which does not depend on $\theta$. Define the reduced policy
$\bar\pi_t(a\mid s)=\overline{\Prob}^\pi(A_t=a\mid S_t=s)$. Because the
history-given-state law is $\theta$-independent, an induction on $t$ shows that
$\bar\pi$ reproduces the joint law of $(S_t,A_t)$ under every configuration
simultaneously: if $P_\theta^{\bar\pi}(S_t=s)=P_\theta^\pi(S_t=s)$, then applying
$\bar\pi$ and the ($\theta$-dependent) transition of $S_t$ preserves the equality
at $t+1$, for all $\theta$ at once. Hence optimizing over $S_t$-conditioned
policies loses nothing.

\emph{(II) Policies are exactly the flow-feasible occupancies.}
For any policy, summing the one-step dynamics over histories
gives the flow constraints of the main paper: the process starts at $(v_0,0)$
(Eq.~6), the mass entering a state is split among its actions
(Eq.~7), and mass moves to successors according to the posterior-mixture
predictive $\bar\Obs_{b_n}(y\mid v,a)=\sum_\theta b_n(\theta)\Obs_\theta(y\mid v,a)$,
which is the correct one-step law of $S_t$ under $\overline{\Prob}^\pi$ (Eq.~8).

Conversely, given any $(x,m)$ satisfying Eqs.~(6)--(8), the
recovery rule $\bar\pi_t(a\mid s)=x_t(s,a)/m_t(s)$ (whenever $m_t(s)>0$, arbitrary
otherwise) defines a policy whose occupancies are exactly $(x,m)$, by the same
flow recursion read forward. So the feasible set of Eqs.~(6)--(8) is precisely the
set of achievable occupancies, and it is cut out by \emph{linear} constraints.

\emph{(III) One occupancy scores every configuration.}
The occupancies are computed once, under the mixture. To read off how the same
policy behaves under a specific $\theta$, compare the two laws on the count state.
Using the factorization of part~(I), for $s=(v,n)$,
\begin{align}
   \frac{P_\theta^\pi(S_t=s)}{\overline{\Prob}^\pi(S_t=s)}
=\frac{L^{(n)}(\theta)\sum_{h:S_t(h)=s}C(h)}
      {\big(\sum_{\theta'}b_0(\theta')L^{(n)}(\theta')\big)\sum_{h:S_t(h)=s}C(h)}\notag\\
=\frac{L^{(n)}(\theta)}{\sum_{\theta'}b_0(\theta')L^{(n)}(\theta')}
=\frac{b_n(\theta)}{b_0(\theta)}, \notag
\end{align}

where the policy factor $\sum_h C(h)$ cancels and the last equality is Bayes'
rule. Thus the reweighting $\omega_\theta(s)=b_n(\theta)/b_0(\theta)$ converts the
mixture occupancy into the configuration-specific one,
$m_t^\theta(s)=\omega_\theta(s)m_t(s)$ and $x_t^\theta(s,a)=\omega_\theta(s)x_t(s,a)$,
with no per-configuration replanning. Thus, for any bounded stage rewards
$R_t^\theta$ and terminal rewards $G^\theta$, the value under $\theta$,
\begin{align}
J_\theta(x,m)=\sum_{t<H}\sum_{s,a}\omega_\theta(s)\,x_t(s,a)\,R_t^\theta(s,a)\notag\\
+\sum_{s}\omega_\theta(s)\,m_H(s)\,G^\theta(s),\notag
\end{align}

is a \emph{linear} function of $(x,m)$ (the weights $\omega_\theta$ are fixed
constants determined by the count in $s$).

\emph{(IV) The worst-case plan is a single LP.}
By parts (I)--(II), the worst-case problem
$\sup_\pi\min_{\theta}\E_\theta^\pi[\sum_{t<H}R_t^\theta(S_t,A_t)+G^\theta(S_H)]$
equals $\max_{(x,m)\text{ feasible}}\min_\theta J_\theta(x,m)$. The inner minimum
of finitely many linear functions is concave in $(x,m)$. Introducing an epigraph
variable $z$ linearizes it, with:
\begin{align}
   \max_{x,m,z}\ z
\quad\text{s.t.}&
z\le J_\theta(x,m)\notag\\
&\forall\theta\in\Theta,\quad
(x,m)\ \text{satisfies (6)--(8)}.\notag
\end{align}

At the optimum $z=\min_\theta J_\theta(x,m)$ (each constraint holds, and $z$ is
pushed up to the smallest $J_\theta$), so the LP value equals the worst-case
value, and its maximizer induces, via the recovery rule of part~(II), the deployed
policy. Replacing the objective by $\sum_\theta b_0(\theta)J_\theta(x,m)$ gives the
prior-averaged variant.
\end{proof}

\subsubsection{Terminal-Reward Construction ($G_{\rm cert}$).}
\label{app:gcert}

The planner's objective is to maximize the probability of certifying a label by
the horizon. The stopping event is a first-hitting event on the belief set
$\mathcal T_\delta=\{b:\phi(\mathcal K_\delta(b))\text{ is a singleton}\}$. Since
the belief $b_n$ is a function of the counts $n$, membership $b_n\in\mathcal T_\delta$
is a function of the count state alone. Two observations turn this into an LP
reward. First, a
belief that satisfies the singleton condition at some time may fail it later, as
adding evidence can revive a previously excluded rival. A terminal indicator
$\mathbf 1\{b_{N_H}\in\mathcal T_\delta\}$ would therefore undercount, crediting
only runs that happen to sit in $\mathcal T_\delta$ exactly at the horizon.
Second, this is fixed by augmenting the count state with a monotone hit
flag:
\[
h_{t+1}=h_t\vee\mathbf 1\{b_{N_{t+1}}\in\mathcal T_\delta\},\qquad h_0=0,
\]
which records whether $\mathcal T_\delta$ has \emph{ever} been reached by time
$t{+}1$. Setting $G_{\rm cert}(v,n,h)=h$, the terminal value equals $1$ exactly on
runs that hit $\mathcal T_\delta$ at or before $H$, so
\[
\E_\theta^\pi[G_{\rm cert}(S_H)]=\Prob_\theta^\pi(\tau_\delta\le H),
\]
the by-horizon certification probability. Operationally the flag is a planning surrogate that makes ``ever hit by $H$'' a
terminal-measurable quantity, so it can enter the LP through the linear terminal
reward of part~(III).

\section{Supplementary: Experimental Details and Reproducibility}
\label{app:experiments}

All topologies share the 16 binary defense profiles, eight-symbol observation alphabet, action vocabulary, and profile-dependent observation kernels described in main paper. They differ only in graph connectivity and the locations at which capability-relevant evidence is available. 

\subsection{Automata topology specification}
KC-short and KC-deep are reversible prerequisite chains whose shallow enumeration evidence distinguishes \textsc{decoy}, while the monitored-file tamper probe distinguishes \textsc{cleanup} only after reaching a privileged node.  Foreclose modifies KC-deep so that a transition can permanently remove access to the deep witness.  Safe--risky presents a branch between a route whose deep evidence is diagnostic for every profile and a tempting route that is highly informative on some profiles but aliases \textsc{cleanup} on others.  Sparse grid distributes the shallow and deep witnesses across distinct, readily reachable grid locations.  This collection separates three properties relevant to the theory: prerequisite depth, irreversible loss of evidence, and distributed versus access-asymmetric evidence.

\subsection{Comparator reductions}
The external methods are adapted to the finite-profile, discrete-observation automaton so that they share the same likelihood model, feasible-action mask, and certified stopping rule. It is  only their action-selection rules that differ.

\paragraph{Track-and-Stop and Sticky Track-and-Stop.}
At each current graph node, feasible probes are treated as arms.  Track-and-Stop computes the max--min local-KL allocation for the current maximum-posterior profile and follows it using D-tracking.  Sticky Track-and-Stop instead allocates only against profiles with a different target label.  We replace the original methods' stopping rules with the common certified rule, since the comparison concerns sampling policies rather than confidence calibration.

\paragraph{ALINE.}
Our finite-state reduction selects the feasible probe with the largest one-step target-label information gain.  It therefore retains the target-directed acquisition principle while avoiding training a separate amortized neural policy for each synthetic topology.

\paragraph{Inside-Out SMC$^2$.}
We use a practical finite-state, nested-rollout adaptation rather than the original continuous-state particle-filter implementation.  Outer particles are sampled from the exact finite profile posterior; for each candidate first action, inner simulated trajectories estimate risk-sensitive terminal target-label information gain.  The reported setting uses three outer particles, two inner trajectories per outer particle, rollout horizon two, and exponential-utility coefficient two.

\paragraph{Bayesian-risk AFD.}
The discrete adaptation precomputes pairwise Chernoff information between observation kernels and selects the feasible probe maximizing its belief-weighted mean over latent-profile pairs.  This is a greedy finite-alphabet surrogate for active fault diagnosis, not a reproduction of the continuous linear stochastic-system setting of the original reference.

\paragraph{{$\rho$}-POMDP.}
The comparator is a belief-space Monte-Carlo tree-search policy with target-label information-gain reward.  At every decision step it performs root UCB action selection and samples posterior-predictive observations during rollouts.  For the balanced headline experiment, it uses 25 simulations and rollout depth two.  As above, declaration is controlled by the shared certified rule.

\subsection{Reproducibility artifact}
The supplementary archive contains no external data or preprocessing stage.  It includes the automaton builders, the proposed planner, all comparator reductions, and the scripts for the three experiments.  The commands in \texttt{README.md} reproduce Table 1, the objective-directed experiment, and Table 2 (main paper). The corresponding CSV files retain coverage, conditional correctness, accuracy, declaration time, and the configuration-wise stopping-ablation outcomes.  Each cell uses NumPy's \texttt{default\_rng} with seed \(424242\), reinitialized for that cell.  The released code uses \(\delta=0.05\), receding-horizon length \(H=2\), branch-pruning threshold \(0.04\), and \(T_{\max}=160\).

Experiments were executed on macOS~14.6 (Darwin~23.6.0, ARM64) using Python~3.13.13, NumPy~2.5.1, and SciPy~1.18.0.  The implementation is CPU-only and has no GPU dependencies.  The experiment driver executes one method--topology cell at a time in a separate Python process, although it does not explicitly restrict internal NumPy or SciPy threading.  SciPy's HiGHS solver is used for the Track-and-Stop allocation linear program. 

\end{document}